%% file: main.tex
\documentclass{article}

\usepackage[main, final]{neurips_2026_vericode}

\usepackage[utf8]{inputenc} %
\usepackage[T1]{fontenc}    %
\usepackage{url}            %
\usepackage{booktabs}       %
\usepackage{amsfonts}       %
\usepackage{amsmath}        %
\usepackage{amssymb}        %
\usepackage{amsthm}         %
\usepackage{nicefrac}       %
\usepackage{microtype}      %
\usepackage{xcolor}         %
\usepackage{tikz}           %
\usetikzlibrary{positioning,arrows.meta,fit,backgrounds}
\usepackage[hidelinks]{hyperref}
\usepackage{cleveref}

\newtheorem{theorem}{Theorem}
\newtheorem{lemma}{Lemma}

\theoremstyle{definition}

\newcommand{\clinear}{C1}      %
\newcommand{\cmlp}{C2}         %
\newcommand{\cmha}{C3}         %
\newcommand{\cgqa}{C4}         %
\newcommand{\cmoe}{C5}         %
\newcommand{\ceprep}{C6}       %
\newcommand{\ceppart}{C7}      %
\newcommand{\cephyb}{C8}       %
\newcommand{\cfused}{C9}       %
\newcommand{\weiz}[1]{}

\title{From Vibe-Coding to Verified-Coding: A Case Study in
       Human-Architected, AI-Assisted, Human-Audited Verification of
       MoE-Inference Support in nano-vLLM}

\author{%
  Jun Yang\thanks{Equal contribution.} \\
  University of Chicago \\
  \texttt{juny@uchicago.edu} \\
  \And
  Wei Zhang\footnotemark[1] \\
  IBM \\
  \texttt{weiz@us.ibm.com} \\
  \AND
  Kexin Pei \\
  University of Chicago \\
  \texttt{kpei@uchicago.edu} \\
  \And
  Shyam Ramji \\
  IBM \\
  \texttt{ramji@us.ibm.com}
}

\begin{document}

\maketitle

\input{abstract}
\input{intro}

\input{micro_benchmark}
\input{integration_new}

\input{related}

\input{conclusion}

\begin{ack}
We thank the anonymous reviewers for their valuable feedback.
\end{ack}

\bibliographystyle{plainnat}
\bibliography{references}

\appendix

\input{appendix}

\end{document}

%% file: abstract.tex
\begin{abstract}
AI4Code models have made ``vibe-coding'' routine, yet the correctness of
AI-generated code still rests on testing, not verification. As agents grow able
to draft proofs cheaply, a division of labor emerges: a domain expert architects
the system and states each subcomponent's properties, an AI agent drafts the
proofs, a human expert audits them against a composition theorem, and an agent
assembles the verified components end-to-end. We instantiate this workflow in a
\emph{brown-field} case study of adding Qwen3-30B-A3B Mixture-of-Experts (MoE)
inference to \texttt{nano-vLLM}, a pedagogical vLLM fork. This task requires
composing grouped-query attention (GQA), tensor (TP), expert (EP), and data (DP)
parallelism, a fused-MoE Triton kernel, and machine-checked contracts for their
composition.

Our contributions are threefold. \textbf{(1) A verified microbenchmark suite:}
nine hand-implemented subcomponents, each with an AI-drafted Verus
contract specifying shape, dtype, and routing/sharding invariants that Verus
machine-checks and a human audits against the implementation; the artifact is
released as open source. \textbf{(2) A composition theorem:} the composed MoE variants refine
a common reference semantics in the Verus model and satisfy four global
properties (completeness, disjointness, data-race and deadlock freedom); 
it
certifies the functional correctness of two equivalent block-level implementation replacements:
a fused Triton kernel for the per-expert
FFN loop, and a single \texttt{all-reduce} for three \texttt{all-to-all}s in the
EP schedule at $\mathrm{dp}{=}1$. \textbf{(3) An agent-composed integration:}
given the components and their contracts, a coding agent builds the end-to-end
\texttt{nano-vLLM} model, matching vLLM's GSM8K accuracy. Swapping in the
certified-equivalent variants yields up to $1.43\times$ end-to-end speedup
($1.24\times$ from the fused Triton kernel, $1.15\times$ from the single
\texttt{all-reduce}), with production vLLM's hand-tuned kernels remaining
$1.5$--$2.6\times$ faster at matched accuracy.

Together, this work demonstrates an approach for using AI models to build verifiable
critical-system software, such as model inference infrastructure.
\end{abstract}

%% file: intro.tex
\section{Introduction}

Writing provably correct software is hard, and the spread of AI-assisted
``vibe coding'' sharpens the problem from both sides: code is easier than ever
to produce, and its correctness is routinely \emph{asserted} rather than
verified, especially where components meet during whole-system
integration~\citep{martinez2026next}.
Formal verification offers the strongest possible guarantee, but historically
at a forbidding price. Pioneering efforts such as verified
compilers~\citep{leroy2009compcert} and operating-system kernels~\citep{klein2009sel4}
demanded world-class expertise and proof-to-code ratios of several lines of proof per line of code.
Verified distributed
systems~\citep{hawblitzel2015ironfleet} and cluster-management
controllers~\citep{sun2024anvil} broadened the technique's reach but reinforced
the same lesson: proofs are expensive and expert-bound. A recent shift changes
this calculus: coding agents can now \emph{draft} machine-checkable proofs at
a fraction of the human cost~\citep{yang2026autoverus,yang2026exverus}, moving
the expert's role from \emph{writing} proofs to \emph{auditing} them.

We ask whether that shift makes end-to-end verified coding practical for a real
engineering task, and answer with a \emph{brown-field} case study: adding Qwen
mixture-of-experts (MoE) inference support~\citep{yang2025qwen3technicalreport} to
\texttt{nano-vLLM}~\citep{nanovllm}, a 1{,}200-line pedagogical fork of the vLLM
serving engine~\citep{kwon2023efficient}. Supporting MoE inference requires coordinated changes across multiple parts
of the engine:
it requires tensor-parallel (TP) dense layers, grouped-query attention (GQA), a sparse
router with expert compute, expert-parallel (EP) dispatch across GPUs, and a fused
MoE GPU kernel. Together, these span the tensor-, data-, and expert-parallel design
space and its collective-communication schedules.

Our workflow keeps the human expert where judgment matters and delegates the
mechanical work to agents. A domain expert (i)~decomposes the feature into a
suite of small components, (ii)~implements each, and (iii)~states the contract
each must satisfy, centered on four global correctness goals:
\emph{completeness} and \emph{disjointness} of the work (i.e., every token processed
exactly its top-$k$ times, none dropped or double-counted), \emph{data-race
freedom}, and \emph{deadlock freedom}. A coding agent then drafts the
corresponding proofs in Verus~\citep{lattuada2023verus}; each is first
machine-checked and then audited by a human verification expert, whose audit is
the correspondence check between the Verus model and the implementation.
Finally, given the verified components and the contracts that let them compose,
a coding agent assembles the end-to-end integration inside
\texttt{nano-vLLM}.

The assembled system reaches functional parity with the production vLLM engine
on Qwen3-30B-A3B on the widely-used GSM8K benchmark. More importantly, because the composition
certifies which components are \emph{functionally interchangeable}, we can swap
in faster but provably equivalent implementations without changing the modeled
MoE semantics: a fused-MoE Triton kernel replaces the per-expert Python loop, and
(at $\mathrm{dp}=1$) a single \texttt{all-reduce} replaces the expert-parallel
\texttt{all-to-all} dispatch, yielding up to $1.43\times$ end-to-end speedup.

This paper makes the following contributions:
  \textbf{(1) A verified microbenchmark suite.} We treat MoE support as a
    brown-field task and decompose it into nine hand-implemented
    microbenchmarks. For each, a coding agent drafts a Verus proof capturing
    its share of the four goals above, which Verus machine-checks and a human
    audits both for soundness and for correspondence to the implementation. The
    open-source artifact is available at
    \url{https://github.com/weidotwisc/moe_inference_verify_microbench}.
   \textbf{(2) A composition theorem.} We show the components composed by
    Hoare-style contract chaining: each component's postcondition discharges
    the next's precondition, so the four goals, proved once per component, hold
    for the assembled MoE implementation. The composed variants refine a shared
    MoE reference model, and the same theorem
    certifies the two functional-equivalence swaps above, which is what makes
    their speedups safe to adopt.
   \textbf{(3) An agent-composed brown-field integration.} A coding agent,
    given the microbenchmarks and their audited contracts, produces the
    end-to-end integration on \texttt{nano-vLLM}. It matches vLLM's accuracy and delivers the speedups
    above; more tellingly, several routing-offset bugs slip past the end-to-end
    accuracy benchmark. Each violates a structural invariant that the component
    contracts formalize but that accuracy testing cannot see.

%% file: micro_benchmark.tex
\section{Decomposition and Compositional Verification}
\label{sec_micro_bench}

\subsection{Overall Architecture}

Adding MoE support to \texttt{nano-vLLM} requires four pieces absent from the
original system: tensor-parallel grouped-query attention (GQA), a sparse router
with per-expert computation, expert-parallel dispatch, and a fused Triton expert
kernel~\citep{tillet2019triton}. Before implementing these components, the human
architect chooses how data, tensor, and expert parallelism fit together.
Following vLLM's expert-parallel organization~\citep{vllmep}, we set
$\mathrm{ep}=\mathrm{tp}\times\mathrm{dp}=W$, where $W$ is the number of ranks
participating in one MoE execution. The ranks form $\mathrm{dp}$ attention
replicas, each with $\mathrm{tp}$-way GQA sharding, while the experts are placed
once across all $W$ ranks. This choice
determines the required collectives while allowing any $(\mathrm{dp},\mathrm{tp})$
factorization that satisfies the constraint, so the layout remains tunable to
the hardware.

Once that decision is fixed, the architect can decompose the task along
its natural composition seams into the architecture of \Cref{fig:moe-arch}
and the component suite of Table~\ref{tab:microbench}. Each component is small
enough to specify formally, yet together they
compose into the full transformer block\footnote{By \emph{transformer block} we
mean a full Qwen3-MoE decoder block comprising the grouped-query-attention sub-layer and
the MoE feed-forward sub-layer together, with their intervening residual adds
and RMS normalizations.}. 
\input{fig_moe_arch}

\begin{table}[t]
\centering
\small
\caption{Component decomposition and associated Verus proof artifacts.}
\label{tab:microbench}
\begin{tabular}{ll}
\toprule
\textbf{ID / component} & \textbf{What it introduces} \\
\midrule
\clinear\ Linear TP  & column + row parallel; all-reduce $\Rightarrow$ replicated output \\
\cmlp\ Multi-Layer-Perceptron TP & merged column-parallel + composition (Col$\to$Row) \\
\cmha\ Multi-Headed-Attention TP        & three-way QKV split, attention head-locality \\
\cgqa\ GQA TP        & KV-head replication when $\mathrm{tp} > \mathrm{kv\_heads}$ \\
\cmoe\ MoE baseline  & routing + partition-size correctness, top-$k$ norm \\
\ceprep\ EP replicated ($\mathrm{dp}{=}1$, $\mathrm{tp}{=}\mathrm{ep}$) & replicated input, single all-reduce \\
\ceppart\ EP partitioned ($\mathrm{tp}{=}1$, $\mathrm{dp}{=}\mathrm{ep}$) & partitioned input, all-to-all dispatch \\
\cephyb\ EP hybrid (general, $\mathrm{tp}{\times}\mathrm{dp}{=}\mathrm{ep}$) & input replicated within TP, striped $1/\mathrm{tp}$, closing all-gather \\
\cfused\ Fused MoE (Triton) & tile coverage / disjointness / reduction-by-tiling \\
\midrule
Shared definitions \& axioms & tensor replication, expert sharding, output-equality relation \\
Composition theorems & equivalence theorem + schedule/kernel swaps + four goals \\
\bottomrule
\end{tabular}
\end{table}

The decomposition is itself a human task: choosing where the
component boundaries sit determines both what can be unit-tested and
what can be specified compositionally. We cut at the boundaries where a
component's output type is a clean precondition for the next. For example,
\clinear's row-parallel postcondition ``output is replicated within the TP
group'' is exactly the precondition \ceprep's replicated-input expert-parallel
schedule requires. The three
expert-parallel components (\ceprep--\cephyb) are all the configurations allowed by our parallelism strategies:
$\mathrm{dp}{=}1$ the MoE input is replicated and a single all-reduce
suffices (\ceprep); at $\mathrm{tp}{=}1$ the input is batch-partitioned and
all-to-all dispatch is mandatory (\ceppart); the general configuration
$1<\mathrm{tp}<\text{world}$ is covered by the hybrid schema (\cephyb).

\subsection{What We Prove per Component}
\label{sec:global-goals}
Let $\mathcal{W}$ be the set of logical
work items the sequential specification requires, including tensor shards and
partial products for TP and token--expert assignments for EP, and let
$\mathcal{W}_r$ be the items rank $r$ actually executes. Our proofs target four correctness properties shared by all TP and EP
components.

    \textbf{(1) Completeness.}
    Every required work item is assigned to some rank, executed, and
    folded into its intended output:
    \[
        \textstyle\bigcup_r \mathcal{W}_r = \mathcal{W}.
    \]
    No TP work is dropped, and every
    token--expert assignment is dispatched and returned.

    \textbf{(2) Disjointness.}
    No work item is executed by more than one rank:
    \[
        \mathcal{W}_r \cap \mathcal{W}_s = \varnothing
        \quad\text{for } r \neq s .
    \]
    With completeness, this makes $\{\mathcal{W}_r\}_r$ a
    \emph{partition} of the workload. Deliberate replication, such as
    replicated activations or KV heads under
    $\mathrm{tp} > h_{kv}$ (\cgqa), is modeled as an explicit,
    separate relation rather than as duplicated work.

    \textbf{(3) Data-race freedom.} Concurrent operations never make
    unsynchronized conflicting accesses to the same location. Writes
    either exist in disjoint locations (TP column-parallel shards,
    fused-kernel output tiles) or are combined through a synchronized
    operation, namely an atomic scatter-add (\verb|index_add_|) or a
    collective (the TP row-parallel \texttt{all-reduce}, the EP
    dispatch/combine \texttt{all-to-all}).

    \textbf{(4) Deadlock freedom.} Every collective is invoked by all
    participating ranks in the same order (the TP \texttt{all-reduce},
    the EP \texttt{all-to-all}/\texttt{all-gather}), so under the
    communication runtime's progress guarantee the distributed execution
    always makes global progress.

Our strategy is to establish all four locally for each component and let the composition theorem
(Section~\ref{sec:composition-proof}) lift them to the assembled transformer
block, rather than re-proving them on the whole system. Each component thus need
only prove these goals for itself. Appendix~\ref{app:components} describes what
each component computes, its contract and lemmas, how it establishes these
goals, and the used axioms.

\input{sec2_4_2_5_rewrite_concise}

\subsection{Human Audit and Verification Summary}
\label{sec:audit-results}

A human expert reviewed every lemma, its assumptions, and its correspondence to
the implementation.

The audit removed \textbf{13} unintended trusted proof bodies and strengthened
\textbf{21} vacuous postconditions. Eight of these revisions affected claims
used directly by the composition theorem. The final artifact contains
machine-checked component and composition proofs that verify with zero errors.
The model makes three explicit assumptions: matrix multiplication is correct, \texttt{argsort} returns a permutation, and collective operations satisfy their specified postconditions.

%% file: fig_moe_arch.tex
\begin{figure*}[t]
\centering
\includegraphics[width=\textwidth]{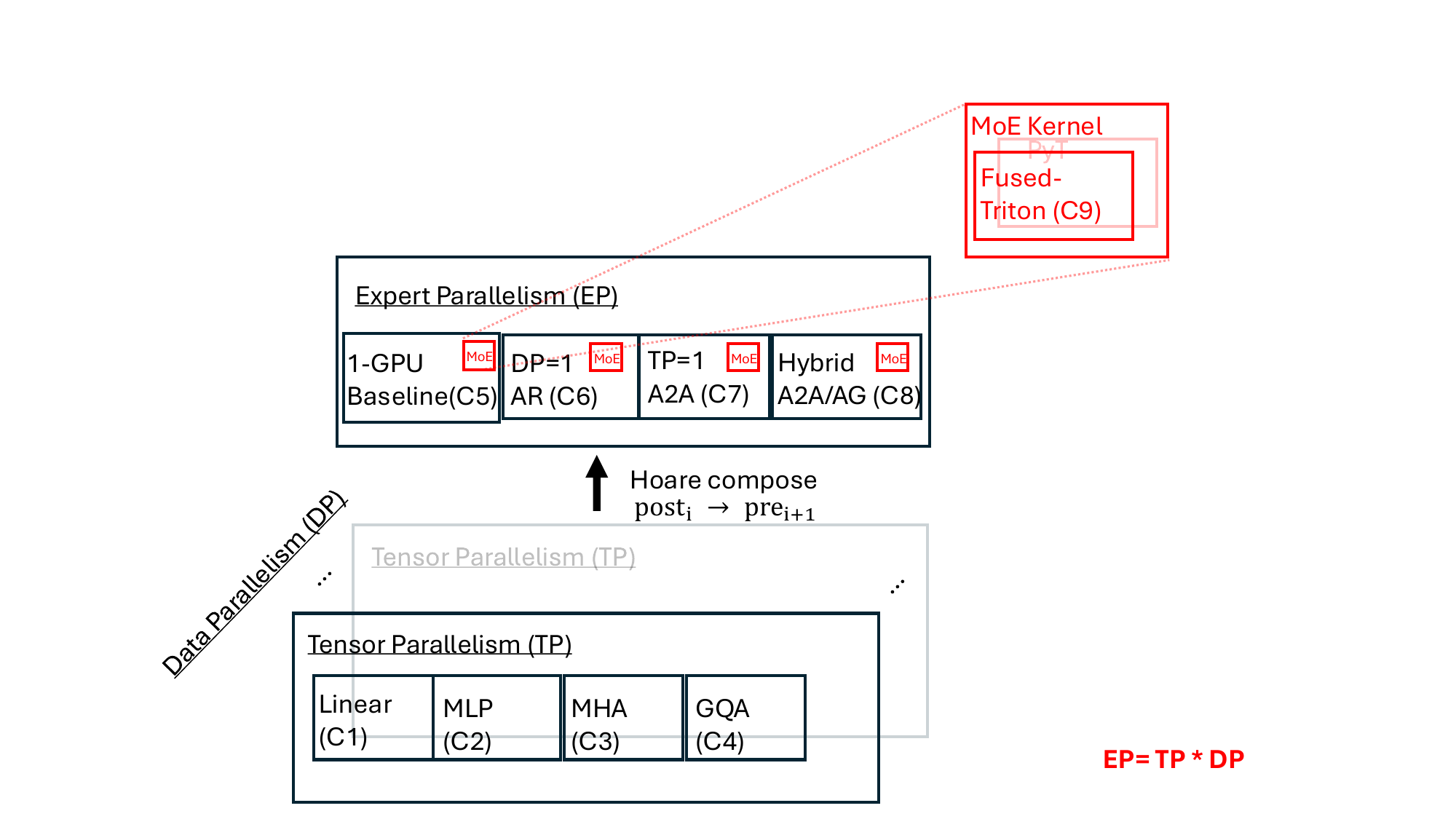}
\caption{\textbf{Overall design and how the components compose.}
Tensor-parallel blocks form the attention path: \clinear, \cmlp, and
grouped-query attention \cgqa\ (\cmha\ is its multi-head base case); the MoE
layer is the single-GPU reference (\cmoe) refined by three expert-parallel
regimes: $\mathrm{dp}{=}1$ with a single \texttt{all\_reduce} (\ceprep),
$\mathrm{tp}{=}1$ with \texttt{all\_to\_all} dispatch (\ceppart), and the general
hybrid (\cephyb). The fused Triton kernel (\cfused) provides the per-expert
compute. Under $\mathrm{ep}=\mathrm{tp}\cdot\mathrm{dp}=\text{world}$, DP
replicates the attention block, TP shards it within each group, and each expert
is placed once across all GPUs. Components compose by Hoare-style contract
chaining ($\mathrm{post}_i\Rightarrow\mathrm{pre}_{i+1}$), each establishing its
share of the four goals: \textbf{completeness}, \textbf{disjointness} (every
token is processed exactly its top-$k$ times),
\textbf{data-race freedom}, and \textbf{deadlock freedom}.}
\label{fig:moe-arch}
\end{figure*}

%% file: sec2_4_2_5_rewrite_concise.tex
\subsection{Compositional Verification}
\label{sec:composition-proof}

The above component proofs establish local contracts over different
interfaces. Tensor-parallel layers prove sharding and replication properties.
Routing proves that token--expert assignments are permuted without loss or
duplication.
Expert parallelism proves unique expert ownership.
The fused
kernel proves correctness for each routed row. These statements do not compose
directly because they refer to different representations. We therefore
introduce a shared MoE semantics and prove bridge lemmas that translate each
component contract into properties of this common model.

\paragraph{Shared MoE semantics.}
For a batch of $T$ token states, let $k$ be the number of selected experts per
token.  A logical work item is a pair
$w=(t,j)\in\mathcal{W}=[0,T)\times[0,k)$, where $j$ identifies one top-$k$
slot of token $t$.  If $e_{t,j}$ and $g_{t,j}$ denote the selected expert and
router weight, respectively, the contribution associated with $w$ is
\begin{equation}
  c(t,j)=g_{t,j}\,E_{e_{t,j}}(x_t).
  \label{eq:work-contribution}
\end{equation}
Here $E_e$ is the mathematical function of expert $e$.  
The composition proof treats $E_e$ as an abstract expert function; its internal
gate, up, and down computations are verified separately at the kernel level.
The reference MoE semantics
is
\begin{equation}
  \mathcal{M}(x)_t = \sum_{j=0}^{k-1} c(t,j).
  \label{eq:composition-moe-spec}
\end{equation}

Four predicates connect a concrete component execution to
Eq.~\eqref{eq:composition-moe-spec}.  \emph{Routing consistency} states that
the order produced by routing is a permutation of $\mathcal{W}$; hence routing
can reorder work but cannot add, remove, or duplicate a token--expert
assignment.  \emph{Expert partitioning} assigns every expert to one owner
rank.  \emph{Input replication} states that all ranks in the relevant group
observe the same MoE input.  Finally, \emph{fused-row correctness} states that
the fused path supplies exactly $c(t,j)$ for each routed row.  
Together, these predicates form the interface between the component proofs and
the composition theorem, exposing exactly the facts needed to derive the shared
MoE semantics.

\paragraph{Discharging the composition premises.}
The bridge has four steps. (i)~Attention's output all-reduce makes its result
replicated across the TP group; residual-add and RMS normalization, being
deterministic functions of the same per-rank operands, preserve that equality
and yield a replicated MoE input. This step uses attention's replication
postcondition.
(ii)~The routing component's inverse-pair \texttt{argsort} contract gives a
bijection between canonical work indices and the routed order, establishing
routing consistency. (iii)~The expert-parallel component's contiguous ranges
give a unique owner per expert. (iv)~The grouped-GEMM proof establishes the three matmuls and their SiLU product at the Triton DSL level, and a
representation relation maps each DSL row to its weighted expert output, yielding
fused-row correctness.

The schedule-comparison instance uses the topology in which the tensor- and
expert-parallel groups coincide with the world group. Under our case constraint,
this is the replicated-input
configuration.  The all-to-all implementation additionally requires the
number of input rows to be divisible by the number of participating ranks,
because its source rows are divided into equal contiguous slices.

\begin{theorem}[Compositional MoE refinement]
\label{thm:component-connected-refinement}
Assume a well-formed replicated-input topology in which the tensor- and
expert-parallel groups coincide with the world group.  Assume further that
routing is consistent and that the experts form a complete contiguous
partition.  For an all-to-all schedule, also assume the equal-slice
divisibility condition; for a
fused kernel, also assume its offset, DSL-execution, and representation
contracts.  Then each admissible
composition of communication schedule and expert kernel returns
$\mathcal{M}(x)$ in the shared exact model.  Applying the same residual-add
context to the implementation and specification preserves this equality.
\end{theorem}

\paragraph{Proof structure.}
The proof factors along the two implementation choices.  At the kernel layer,
the per-expert loop, the routing-ordered loop, and the fused grouped-GEMM all
refine Eq.~\eqref{eq:composition-moe-spec}.  The routing-ordered execution is
equivalent to the canonical execution because its work sequence is a
permutation of $\mathcal{W}$.  The fused execution is equivalent because its
$i$th output is the contribution attached to the $i$th routed work item.  At
the schedule layer, the all-reduce path and the all-to-all path are separately
shown to preserve those contributions.  Composing the two refinements proves
the theorem for every admissible schedule--kernel pair. Finally, congruence of
residual addition lifts MoE equality into the surrounding block context.

\paragraph{Safety consequences.}
The routing permutation
contains every required $(t,j)$ (completeness) with multiplicity at most one
(disjointness), and a separate condition excludes non-required items.
Conflicting output accumulations are modeled as an atomic scatter-add. The
fused DSL separately proves disjoint output-tile ownership. Deadlock freedom is
proved in a transition system over each rank's program counter and collective
trace: for both schedules, every reachable non-final state enables a matching
collective transition.

\subsection{Functional Equivalence of MoE Variants}
\label{sec:functional-equiv}

The refinement theorem gives a direct criterion for safe substitution.  Let
$F_{s,q}(x)$ denote the output obtained with schedule $s$ and expert kernel
$q$, where
\[
  s\in\{\textsc{AllReduce},\textsc{AllToAll}\},\qquad
  q\in\{\textsc{Loop},\textsc{Fused}\}.
\]
For every admissible pair $(s,q)$, Theorem~\ref{thm:component-connected-refinement}
establishes
\begin{equation}
  F_{s,q}(x)=\mathcal{M}(x).
  \label{eq:variant-refinement}
\end{equation}
Consequently, any two admissible variants are equal by transitivity:
\begin{equation}
  F_{s_1,q_1}(x)=\mathcal{M}(x)
  \ \wedge\
  F_{s_2,q_2}(x)=\mathcal{M}(x)
  \quad\Longrightarrow\quad
  F_{s_1,q_1}(x)=F_{s_2,q_2}(x).
  \label{eq:equiv}
\end{equation}
\paragraph{Schedule substitution.}
In the all-reduce schedule, rank $r$ evaluates contributions whose experts it
owns and accumulates them into a rank-local partial output,
\begin{equation}
  P_r[t]
  = \sum_{j:\,\operatorname{owner}(e_{t,j})=r} c(t,j).
  \label{eq:rank-local-partial}
\end{equation}
Unique expert ownership partitions the terms of
Eq.~\eqref{eq:composition-moe-spec}; therefore an elementwise sum over ranks
reconstructs the reference output:
\begin{equation}
  \sum_r P_r[t]
  = \sum_{j=0}^{k-1} c(t,j)
  = \mathcal{M}(x)_t.
  \label{eq:all-reduce-refinement}
\end{equation}
In the all-to-all schedule, each routed record moves from its source rank to
the owner of its selected expert, retains its token identity and router weight
during expert evaluation, and returns to its source for combination.  The
dispatch--compute--combine round-trip theorem proves that this transformation
neither loses nor duplicates a record.  The returned records therefore contain
the same contributions as Eq.~\eqref{eq:composition-moe-spec}.  Since both
schedules refine $\mathcal{M}$, they are functionally equivalent under the
topology and input-partitioning premises stated above.

\paragraph{Kernel substitution.}
The loop kernel evaluates $E_{e_{t,j}}(x_t)$ once for each routed work item.
The fused kernel instead groups rows by expert and evaluates tiled matrix
multiplications.  Its proof has two parts.  Tile-coverage and tile-disjointness
lemmas assign every valid output element to exactly one program instance.
Reduction lemmas prove that each tiled dot product, each grouped matrix
multiplication, and the composed gate--up--down computation equal the
corresponding mathematical expert function.  The representation bridge then
identifies each fused row with the expert output of the same routed work item;
scaling by that item's router weight yields $c(t,j)$.  Hence the loop and fused
kernels refine the same $\mathcal{M}$ for either
communication schedule.

\begin{theorem}[Two-by-two variant equivalence]
\label{thm:variant-grid}
Under the premises of Theorem~\ref{thm:component-connected-refinement}, the
four combinations of all-reduce or all-to-all communication and loop or fused
expert computation are pairwise equal in the shared exact model.
\end{theorem}

The theorem establishes contextual substitutability inside the transformer block:
the attention computation, residual path, router inputs, and model parameters
are held fixed while one MoE implementation is replaced by another.  This is
stronger than agreement on token counts or output shapes, because it proves
equality of the modeled MoE result.

\paragraph{Mechanization boundary.}
The composition model uses exact arithmetic and represents each routed token
row by an abstract scalar value; the fused expert's feature-wise matrix
arithmetic is verified separately at the Triton DSL level. Correspondence
between Python control flow and the schedule model, collective calls and their
modeled postconditions, the Triton source and its DSL model, and modeled atomic
accumulation and the runtime primitive is audited. The end-to-end experiments
in Section~\ref{sec_integration} exercise these implementation boundaries.

%% file: integration_new.tex
\section{Integration and End-to-End Validation}
\label{sec_integration}
\label{sec:evaluation}

\paragraph{Experimental setup.}
A coding agent integrates the components into Qwen3-30B-A3B ($H{=}2048$,
$I{=}768$, $E{=}128$, top-$k{=}8$, bf16) inside \texttt{nano-vLLM}. All
experiments use one node with eight A100-SXM4-80GB GPUs connected by NVLink.
Each request runs on one 8-GPU replica. The implementation uses PyTorch~2.11 and Triton~3.6; the proofs are
checked with Verus~\texttt{0.2025.07.12.0b6f3cb}. We evaluate the full
1,319-sample GSM8K test set using 5-shot prompting with greedy decoding. We
report the two \texttt{lm-evaluation-harness} exact-match variants:
\emph{strict} (\texttt{strict-match}) extracts a numeric answer only after a
\texttt{\#\#\#\#} marker, whereas \emph{flex} (\texttt{flexible-extract})
extracts the final numeric string anywhere in the response.
We report generation throughput in tokens/s on the same GSM8K run (completion
tokens divided by the prefill+decode wall-clock) for every configuration.

\subsection{End-to-End Accuracy and Performance}
\label{sec:exp-a}

\paragraph{Ten configurations, comparable accuracy.}
The case constraint $\mathrm{tp}\times\mathrm{dp}=\mathrm{ep}=\text{world}=8$
admits four $(\mathrm{dp},\mathrm{tp})$ layouts: $(1,8)$, $(2,4)$, $(4,2)$,
and $(8,1)$. We run each layout with two expert kernels, a per-expert \emph{loop}
and a \emph{fused} grouped-GEMM,
for eight runs. At $\mathrm{dp}{=}1$, the replicated
input also admits the single \texttt{all\_reduce} schedule in place of
all-to-all dispatch, adding two more for a total of ten (Table~\ref{tab:exp-a-perf}).
All are within $0.009$ of \textbf{vLLM}'s GSM8K strict-match accuracy.

\paragraph{Equivalent in the exact model at $\mathrm{dp}{=}1$.}
The four $\mathrm{dp}{=}1$ variants (both kernels $\times$ both schedules) are not
merely empirically close: the composition theorem (\Cref{sec:composition-proof})
proves them equal in the shared exact model. The experiment supports comparing
their measured throughput. For the six $\mathrm{dp}{>}1$ layouts, \cephyb\
establishes structural routing invariants, and all ten configurations match
vLLM's accuracy.
The fastest theorem-covered variant is $\mathrm{dp}{=}1$ with the
\texttt{all\_reduce} schedule and the fused kernel ($1625$ tok/s), which is
$1.43\times$ the all-to-all loop at matched
accuracy. Across the four matched layouts, production vLLM is
$1.46\times$--$2.60\times$ faster; detailed per-configuration measurements are
reported in \Cref{sec:appendix-runtime}.

\begin{table}[t]
\centering
\small
\caption{End-to-end GSM8K accuracy (strict / flexible) and GSM8K generation
throughput (completion tokens divided by generation wall-clock time) for ten
configurations: four $(\mathrm{dp},\mathrm{tp})$ layouts with two kernels, plus
two \texttt{all\_reduce} variants at $\mathrm{dp}{=}1$. vLLM provides the accuracy
reference.
Bold marks the highest measured throughput.}
\label{tab:exp-a-perf}
\begin{tabular}{llccc}
\toprule
$(\mathrm{dp},\mathrm{tp})$ & Variant (kernel, schedule) & strict & flex & tok/s \\
\midrule
$(1,8)$ & loop, dispatch      & $0.902$ & $0.901$ & $1139$ \\
$(1,8)$ & loop, all-reduce    & $0.903$ & $0.895$ & $1306$ \\
$(1,8)$ & fused, dispatch     & $0.895$ & $0.888$ & $1414$ \\
$(1,8)$ & fused, all-reduce   & $0.898$ & $0.892$ & $1625$ \\
\midrule
$(2,4)$ & loop, dispatch      & $0.905$ & $0.892$ & $1640$ \\
$(2,4)$ & fused, dispatch     & $0.905$ & $0.893$ & $2040$ \\
\midrule
$(4,2)$ & loop, dispatch      & $0.892$ & $0.883$ & $2976$ \\
$(4,2)$ & fused, dispatch     & $0.897$ & $0.886$ & $3543$ \\
\midrule
$(8,1)$ & loop, dispatch      & $0.899$ & $0.889$ & $3131$ \\
$(8,1)$ & fused, dispatch     & $0.900$ & $0.891$ & $\mathbf{3762}$ \\
\midrule
\multicolumn{2}{l}{vLLM (production, \texttt{FusedMoE}; reference)} & $0.897$ & $0.886$ & - \\
\bottomrule
\end{tabular}
\end{table}

\paragraph{End-to-end testing is too coarse for evaluating correctness.}
The four $\mathrm{dp}{=}1$ variants are equal in the exact model
but not bit-identical in \texttt{bf16}: different reduction orders perturb the
low-order bits, and their strict-match accuracy already spans $[0.895, 0.903]$.
If variants we have \emph{proved} equivalent scatter this much, an accuracy
benchmark cannot be expected to flag a subtly \emph{incorrect} one.

\subsection{Injected Bugs Escape End-to-End Evaluation}
\label{sec:exp-b}

To test whether end-to-end accuracy can detect errors inside \cfused, we inject
seven single-edit bugs into the fused kernel and run each through the
\Cref{sec:exp-a} pipeline at
$(\mathrm{dp},\mathrm{tp}){=}(8,1)$ on the full 1,319-sample GSM8K test set, in
the same spirit as \citep{ouyang2024benchmarking,martinez2026next}. Mutations
b1--b3 clear a bf16 mantissa bit in the dispatch buffer, an expert weight, or
the output. Mutation b4 clamps the block output. Mutation b5 moves the last
expert boundary by one
row, b6 drops the final dispatched row, and b7 omits the final-expert offset.

\begin{table}[t]
\centering
\small
\caption{Seven single-edit bugs that alter different operations in the fused
kernel (\cfused), run through the \Cref{sec:exp-a} pipeline at
$(\mathrm{dp},\mathrm{tp}){=}(8,1)$ on the full 1,319-sample GSM8K test set.
This independent rerun uses its own unmodified baseline. Mutation b4 reduces
accuracy from $0.894$ to $0.059$; all other mutations remain within 1.8
percentage points of that baseline.}
\label{tab:exp-b}
\begin{tabular}{llcc}
\toprule
Kernel & Injected bug & GSM8K strict & Verdict \\
\midrule
baseline (\cfused) & none (unmodified) & $0.894$ & not applicable \\
\midrule
\multicolumn{4}{l}{\emph{Numeric: a packing step clears one bf16 mantissa bit}} \\
b1 & dispatch-buffer packing              & $0.890$ & escapes \\
b2 & gate-weight packing                  & $0.895$ & escapes \\
b3 & output packing                       & $0.896$ & escapes \\
\midrule
\multicolumn{4}{l}{\emph{Activation clamp}} \\
b4 & activation clamp on final output & $\mathbf{0.059}$ & \textbf{caught} \\
\midrule
\multicolumn{4}{l}{\emph{Structural routing (offset / tile)}} \\
b5 & offset off-by-one at last expert & $0.887$ & escapes \\
b6 & drops final dispatched assignment & $0.892$ & escapes \\
b7 & final-expert offset omitted      & $0.876$ & escapes \\
\bottomrule
\end{tabular}
\end{table}

\paragraph{GSM8K catches only b4.}
Mutation b4 reduces accuracy from $0.894$ to $0.059$, so we count it as caught.
The other six score between $0.876$ and $0.896$, within 1.8 percentage points
of the unmodified kernel's $0.894$, so we count them as escapes.

The contracts are able to identify the violated properties. Mutations b5 and b7 preserve
offset monotonicity and the final endpoint, but fail the token reservation rule, which requires the
size of each expert block to equal the number of rows routed to that expert.
Mutation b6 leaves the routing metadata unchanged but zeroes the final computed
row, violating the fused-row output contract. We next compare the output of
each mutated kernel directly with a PyTorch implementation.

\subsection{Direct Kernel Tests Still Depend on Inputs}
\label{sec:exp-c}

The GSM8K experiment in \Cref{sec:exp-b} checks the final answer generated by
the model. It never checks the array returned by the mutated fused kernel. In
this experiment, we instead compare that array with the result of the same
computation in PyTorch.

Following KernelBench~\citep{ouyang2025kernelbench}, each trial gives the
Triton and PyTorch implementations the same sorted input rows, expert offsets,
and weights. The input rows and weights are bf16; the offsets are integers. The
PyTorch implementation converts the input rows and weights to fp32 and
evaluates the three GEMMs and the activation in fp32, with TF32 disabled. We
compare every Triton output element $y$ with the corresponding PyTorch output
element $\hat y$. The test rejects the Triton kernel if its output is not bf16,
contains a nonfinite value, or has any element for which
$|y-\hat y|>0.05+0.05|\hat y|$.

We test the unmodified kernel and the seven mutations from
\Cref{sec:exp-b} on one A100-SXM4-80GB. Each kernel runs with five random seeds
on seven workloads, giving 35 trials per kernel. Six workloads are synthetic.
They cover balanced routing; expert blocks with exactly 64 rows; empty and
one-row experts; expert blocks with 63, 64, 65, 127, 128, and 129 rows; skewed
routing; and Qwen3-sized matrices with partial tiles. The seventh workload uses
a 16-expert row-count profile published by TritonBench for Qwen3 grouped GEMM
($H{=}2048$, $I{=}768$, and 7,872 rows in total).

\begin{table}[t]
\centering
\small
\caption{Direct comparison with the fp32 PyTorch implementation. ``Output
differs'' counts trials in which at least one bf16 element differs between the
mutated and unmodified kernels. ``Test rejects'' counts trials in which the
mutated kernel returns an array with the wrong data type or a nonfinite element,
or violates
$|y-\hat y|\le 0.05+0.05|\hat y|$ for at least one element.}
\label{tab:exp-c-kernel}
\begin{tabular}{lrrrrrrrr}
\toprule
& unmodified & b1 & b2 & b3 & b4 & b5 & b6 & b7 \\
\midrule
Output differs & $0/35$ & $35/35$ & $35/35$ & $35/35$ & $35/35$ & $30/35$ & $35/35$ & $30/35$ \\
Test rejects   & $0/35$ & $0/35$  & $0/35$  & $0/35$  & $35/35$ & $30/35$ & $35/35$ & $30/35$ \\
\bottomrule
\end{tabular}
\end{table}

\paragraph{Direct comparison rejects each of b4--b7 in at least one trial.}
The unmodified kernel passes all 35 trials. The test rejects b4 and b6 in every
trial and rejects b5 and b7 in 30 of 35 trials. Thus it rejects four mutations
at least once, while the GSM8K experiment catches only b4. For example, b6
changes a kernel output element in every trial and is always rejected here. In
the GSM8K experiment, however, b6 scores $0.892$ and the unmodified kernel
scores $0.894$, so accuracy does not identify b6.

\paragraph{The test still misses injected mutation bugs.}
Mutations b5 and b7 change the boundary of the final expert. They are rejected
in the 30 trials that assign at least one row to that expert. In the other five
trials, the final expert has no rows, so the mutated and unmodified kernels
return byte-identical arrays. Mutations b1--b3 present the other case: their
outputs differ from the unmodified kernel in all 35 trials, but no element
falls outside the allowed distance from the PyTorch result. The test therefore
accepts all three mutations in every trial. These two cases show that the
number of rejected trials depends on both the selected inputs and the numerical
threshold.
This dependence on selected workloads motivates verification: unlike these 35
trials, \textit{the Verus contracts cover every valid modeled input.}

%% file: related.tex
\section{Related Work}
\label{sec:related}

\paragraph{Formal verification of systems.}
Machine-checked verification has reached compilers, OS kernels, distributed
systems, GPU kernels, and MPI collectives~\citep{leroy2009compcert,
klein2009sel4,hawblitzel2015ironfleet,sun2024anvil,betts2012gpuverify,
vo2009formal}, but requires substantial manual expertise. AutoVerus, ExVerus,
and Baldur show that LLMs can draft or repair proofs, primarily for small,
self-contained programs~\citep{yang2026autoverus,yang2026exverus,
first2023baldur}. We instead decompose an inference feature into human-audited
component proofs and connect them with a composition theorem.

\paragraph{LLM inference engines.}
Modern serving systems combine continuous batching, paged attention, fused
kernels, and MoE dispatch~\citep{yu2022orca,kwon2023efficient,
dao2022flashattention,dao2024flashattention3,tillet2019triton,
rajbhandari2022deepspeed,gale2022megablocks,deepep2024}. Their correctness is
primarily tested, although structural errors such as mis-sharding and dropped
tokens can leave plausible outputs~\citep{gu2026ekka}. As performance-oriented
code is increasingly AI-generated~\citep{yang2025wedge,martinez2026next}, we
specify schedules and kernels with machine-checked contracts in a shared model,
allowing their composition properties to be proved rather than inferred from
regression tests~\citep{yang2023patchcorrectness,lou2024regressiontesting}.

%% file: conclusion.tex
\section{Conclusion}
\label{sec:conclusion}

We presented a brown-field case study in AI-assisted verified coding: adding
Qwen3-MoE inference to \texttt{nano-vLLM} by decomposing the task into nine
microbenchmarks with AI-drafted, human-audited Verus contracts. The composition
theorem connects these contracts and proves completeness, disjointness,
data-race freedom, and deadlock freedom for the assembled transformer block in
the shared model. The integrated engine matches production vLLM's GSM8K
accuracy, and the implementations corresponding to the proved schedule and
kernel substitutions improve end-to-end throughput by up to $1.43\times$.
Together, the component contracts and composition theorem provide a reusable
way to check future implementations one component at a time. Limitations and future work
are discussed in \Cref{sec:future-work}.

%% file: appendix.tex
\input{future_work}

\input{sec2_3_components}

\section{Detailed Runtime Performance Measurement}
\label{sec:appendix-runtime}
\input{integration_wei.tex}

%% file: future_work.tex
\section{Limitations and Future Work}
\label{sec:future-work}

\paragraph{Incrementally verifying faster kernels.}
The composition proof uses the per-expert kernel only through its interface
contract. A new kernel can therefore be added without re-proving the attention,
routing, collective, or block-level theorems: it is sufficient to prove that
the new kernel satisfies the same contract.

Verifying an optimized kernel is therefore an incremental task rather than a
new whole-system proof. As an initial experiment, we used the Kernel
Development Agent (KDA)~\citep{nvlabs_kda} to generate one Triton kernel and one
CUDA kernel for the per-expert computation. Table~\ref{tab:kda-kernels} reports
their measured performance. The generated Triton and CUDA kernels are respectively
$1.81\times$ and $1.31\times$ as fast as the hand-written Triton kernel in this
single-GPU end-to-end experiment.

\begin{table}[t]
\centering
\small
\caption{Performance of two kernels generated by KDA. Each request runs on a
single A100-80GB GPU ($\mathrm{ep}{=}1$, all 128 experts local, no collective).
Accuracy is on the full 1,319-sample GSM8K test set; throughput is GSM8K
generation (completion tokens $\div$ generation wall-clock).}
\label{tab:kda-kernels}
\begin{tabular}{lccc}
\toprule
Fused kernel & strict & flex & tok/s \\
\midrule
hand-written Triton  & $0.889$ & $0.872$ & $769$ \\
KDA-generated Triton & $0.902$ & $0.881$ & $\mathbf{1393}$ \\
KDA-generated CUDA   & $0.898$ & $0.894$ & $1008$ \\
\bottomrule
\end{tabular}
\end{table}

The next step is to prove that each generated kernel implements the existing
fused-kernel contract. Once that local proof is available, the current
composition theorem applies without modification. The current work checks the
source-to-model correspondence by manual audit.

\paragraph{Extending the composition theorem.}
The current end-to-end equivalence proof covers the replicated-input case. A
next step is to prove end-to-end equivalence for partitioned and hybrid inputs
by composing deterministic token striping and the final all-gather with the
same MoE specification.

\paragraph{Additional parallelism and larger models.}
The suite can be extended with sequence parallelism for long-context inference
and evaluated on larger MoE models such as DeepSeek-V3 and
Qwen3-235B-A22B. These settings introduce new obligations, including
conservation of sequence slices across distributed attention.

\paragraph{Traceability from generated code to contracts.}
Generated integration code could record which Verus contract applies at each
component boundary and record the input, output, and routing offsets at that
boundary. Such records would make it easier to identify the component
responsible when an execution violates a checked condition.

%% file: sec2_3_components.tex
\section{Detailed Explanation of Each Component}
\label{app:components}

\paragraph{\clinear\ Linear TP layers.}
Each Transformer feed-forward sublayer projects the hidden representation into
an intermediate space (\textit{project-up}), applies an element-wise nonlinear transformation (\textit{activate}), and
projects the result back to the hidden dimension (\textit{project-down}). Following the original
Megatron formulation~\citep{shoeybi2019megatron}, we write a linear layer as $Y =
XA$, where $X$ is the input activation and $A$ the (row-major) weight.
\footnote{We suppress bias and any PyTorch-specific linear layer weight transpose bookkeeping.}
Tensor parallelism over $P$ devices shards the up-projection \emph{column-wise}
and the down-projection \emph{row-wise}, so the activation in between acts on
disjoint shards with no cross-rank dependency.

\emph{Column parallel (up-projection).} Partition $A$ along its output
columns into $P$ blocks, $A = [A_1, \dots, A_P]$. The product then splits
into independent per-rank blocks that concatenate to the whole:
\begin{equation}
Y = XA = [\,XA_1,\ \dots,\ XA_P\,].
\label{eq:col-parallel}
\end{equation}
Rank $r$ holds only $A_r$, computes $XA_r$, and applies the element-wise
activation locally; no communication is required.

\emph{Row parallel (down-projection).} Partition $A$ along its input rows
and the incoming activation along its columns, $A = [A_1; \dots; A_P]$
and $X = [X_1, \dots, X_P]$. The product becomes a sum of per-rank
partial products, completed by a single \texttt{all-reduce}:
\begin{equation}
Y = XA = \sum_{r=1}^{P} X_r A_r .
\label{eq:row-parallel}
\end{equation}

We prove two properties of this construction.

\begin{lemma}[Column-parallel correctness]
\label{lem:col}
The column-wise split partitions the up-projection weight disjointly and
completely; each rank produces an independent slice of the output with no
communication, and gathering the slices equals the single-device output
(Eq.~\eqref{eq:col-parallel}).
\end{lemma}

\begin{lemma}[Row-parallel correctness and replication]
\label{lem:row}
One \texttt{all-reduce} sums the per-rank partial products into the
single-device output (Eq.~\eqref{eq:row-parallel}) and delivers it
identically to every rank; hence a column-then-row layer maps
TP-replicated input to TP-replicated output.
\end{lemma}
\textbf{Completeness} and \textbf{Disjointness} hold because the shards
partition the output; \textbf{data-race freedom} holds because
column-parallel writes are disjoint and the row-parallel combine is a
single synchronized \texttt{all-reduce}; and that \texttt{all-reduce},
posted by every rank in the group, is \textbf{deadlock-free}. As we will see below, \clinear\ serves as the foundation for the MLP and attention layers (\cmlp--\cgqa).

\paragraph{\cmlp\ Gated MLP layer.}
Modern Transformers replace the two-layer FFN with a \emph{gated} MLP
~\citep{shazeer2020glu}, used by LLaMA~\citep{touvron2023llama},
Qwen~\citep{yang2025qwen3technicalreport}, and DeepSeek~\citep{deepseekv3}. Instead of a
single up-projection, the input is projected by two independent
matrices, a gate $W_g$ and an up $W_u$, whose outputs are combined
by applying an activation to the gate and multiplying element-wise with
the up:
\begin{equation}
H = \sigma(X W_g) \odot (X W_u),
\qquad
Y = H W_d ,
\label{eq:gated-mlp}
\end{equation}
where $\sigma$ is the element-wise SiLU activation and $\odot$ the
Hadamard product. The down-projection $W_d$ is unchanged from
\clinear.

Tensor parallelism shards the gate and up projections by the \emph{same}
column partition, $W_g = [W_{g,1},\dots,W_{g,P}]$ and
$W_u = [W_{u,1},\dots,W_{u,P}]$, so rank $r$ holds the aligned pair
$(W_{g,r}, W_{u,r})$. Because $\sigma$ and $\odot$ act element-wise,
they commute with the column split and the hidden activation factors
into independent per-rank blocks:
\begin{equation}
H = \big[\, \sigma(X W_{g,1})\odot(X W_{u,1}),\ \dots,\
             \sigma(X W_{g,P})\odot(X W_{u,P}) \,\big].
\label{eq:gated-mlp-col}
\end{equation}
In implementation terms, we simply store the gate and up projections as a
single concatenated column-parallel weight $[W_g \,\|\, W_u]$ and reuse the
column-parallel machinery of \clinear\ unchanged; the two halves are recovered
by splitting the output. The down-projection $W_d$ is then row-parallel exactly
as in \clinear, so the whole gated MLP uses a single \texttt{all-reduce}.

\begin{lemma}[Gated-MLP column parallelism]
\label{lem:mlp}
Sharding gate and up on the same column partition keeps each rank's
gate/up blocks aligned; since the SiLU gate and the element-wise product
act column-wise, every rank computes its hidden block locally, and the
gathered blocks equal the single-device hidden activation
(Eq.~\eqref{eq:gated-mlp}).
\end{lemma}
\noindent Composed with the row-parallel down-projection
(Lemma~\ref{lem:row}), the gated MLP inherits the same
replicated-input\,$\Rightarrow$\,replicated-output guarantee.
 \textbf{Completeness} and \textbf{Disjointness} hold for
the merged gate/up partition (Lemma~\ref{lem:mlp}); \textbf{data-race}
and \textbf{deadlock freedom} are inherited unchanged from \clinear's
column/row structure.

\paragraph{\cmha\ Multi-head attention TP.}
On the surface, attention looks different from the MLP, but its
parallel structure is the same. The three projections produce queries,
keys, and values, attention is applied per head, and an output
projection maps back to the model dimension:
\begin{equation}
Q = X W_Q, \quad K = X W_K, \quad V = X W_V,
\qquad
O = \mathrm{Attn}(Q, K, V),
\qquad
Y = O W_O ,
\label{eq:mha}
\end{equation}
where $\mathrm{Attn}$ is scaled-dot-product attention applied
\emph{independently within each of the $h$ heads}. Tensor parallelism
shards $W_Q, W_K, W_V$ by the same head partition. This is the three-way
analogue of the merged gate/up split in \cmlp, so rank $r$ holds a
disjoint subset of heads with its $Q,K,V$ columns aligned. Because
attention has no cross-head dependency, the per-head outputs factor
into per-rank blocks computed with no communication:
\begin{equation}
O = \big[\, \mathrm{Attn}(Q_1,K_1,V_1),\ \dots,\
             \mathrm{Attn}(Q_h,K_h,V_h) \,\big].
\label{eq:mha-heads}
\end{equation}
The output projection $W_O$ is then row-parallel exactly as in
\clinear, costing a single \texttt{all-reduce}.

\begin{lemma}[Attention head-locality]
\label{lem:mha}
Sharding $QKV$ by heads gives each rank a disjoint, complete set of heads
with aligned $Q$, $K$, $V$; since attention is head-local, each rank
computes its heads' outputs locally, and the gathered outputs equal
single-device multi-head attention (Eq.~\eqref{eq:mha-heads}).
\end{lemma}
\noindent Composed with
the row-parallel $W_O$ (Lemma~\ref{lem:row}), attention inherits the same
replicated-input\,$\Rightarrow$\,replicated-output guarantee.
\textbf{Completeness} and \textbf{Disjointness} hold for
the per-head $QKV$ partition (Lemma~\ref{lem:mha}); \textbf{data-race}
and \textbf{deadlock freedom} are inherited from the row-parallel output.
MHA is the $h_{kv}{=}h_q$ special case of grouped-query attention; since
Qwen3-30B-A3B uses GQA, \cgqa\ is the attention block actually composed
end-to-end, with \cmha\ the base case it generalizes.

\paragraph{\cgqa\ Grouped-query attention TP.}
To shrink the key/value cache, Qwen and similar models use grouped-query
attention~\citep{bai2023qwen}: there are $h_q$ query heads but only
$h_{kv} < h_q$ key/value heads, with $g = h_q / h_{kv}$ query heads
sharing each KV head. Queries and the output projection keep the full
$h_q$ heads and shard exactly as in \cmha; the only new difficulty is the
smaller $K$/$V$ projections, which must line up with the query heads that
consume them.

Two cases arise under $P$-way tensor parallelism. When $P \le h_{kv}$ the
KV heads shard cleanly. When $P > h_{kv}$, there are fewer KV heads than
ranks, so we must \emph{replicate}: each KV head is held by
$\rho = P / h_{kv}$ ranks, with rank $r$ reading KV slot
$\lfloor r/\rho \rfloor$. 
The parallel structure is otherwise identical to \cmha: column-parallel
projections, head-local attention, row-parallel output.

\begin{lemma}[GQA with KV replication]
\label{lem:gqa}
Query and output shard by heads as in \cmha; ranks sharing a KV slot hold
bit-identical $K$/$V$, and \texttt{repeat\_interleave} matches KV- to
query-head counts. Hence each rank attends against the correct (possibly
replicated) KV heads, and the gathered outputs equal single-device
grouped-query attention, including the $P > h_{kv}$ replication regime.
\end{lemma}
\noindent The KV-replication support is
our addition on top of \texttt{nano-vLLM}, which otherwise refuses
configurations with $P > h_{kv}$.
\textbf{Completeness} and \textbf{Disjointness} are statements about
\emph{work}: each query head is computed on exactly one rank, so the
computation still partitions cleanly. The KV heads shared by the
$\rho = P/h_{kv}$ replica-sibling ranks are replicated \emph{data}, not
re-executed work. This is the \emph{deliberate replication} that
Section~\ref{sec:global-goals} models as a separate relation, so it never
counts against Disjointness; it instead adds a Completeness obligation that
the sibling copies be bit-identical and \texttt{repeat\_interleave}-aligned
to their query heads (else a head would attend the wrong KV). \textbf{Data-race}
and \textbf{deadlock freedom} are inherited from \clinear.

The remaining components move from dense sharding to \emph{sparse
routing}, and with it the proof obligations shift from ``the weight is
partitioned correctly'' to ``every token reaches exactly its chosen
experts.'' 
\paragraph{\cmoe\ MoE single-GPU baseline.}
The single-GPU baseline holds all tokens, the router, and all
expert weights on one device. Given $N$ tokens, $E$ experts, and a
top-$k$ gate, the layer computes
\begin{equation}
Y_i = \sum_{j=1}^{k} w_{ij}\, \mathcal{E}_{e_{ij}}(X_i),
\qquad
\sum_{j=1}^{k} w_{ij} = 1,
\label{eq:moe}
\end{equation}
where $(e_{i1},\dots,e_{ik})$ are token $i$'s top-$k$ experts (from
$\mathrm{softmax}$ over the router logits $XW_g$), $w_{ij}$ the
normalized routing weights, and $\mathcal{E}_e$ expert $e$'s MLP.

To compute Eq.~\eqref{eq:moe} efficiently, the $Nk$ (token, expert)
pairs are sorted by expert id so each expert's inputs are contiguous,
indexed by an offset array $o\in\mathbb{N}^{E+1}$:
\begin{equation}
o_0 = 0, \qquad o_E = Nk, \qquad o_e \le o_{e+1} .
\label{eq:moe-offsets}
\end{equation}
Expert $e$ processes rows $[o_e, o_{e+1})$; the weighted outputs are then
scattered back to their tokens with an in-place \verb|index_add_|.

\begin{lemma}[Routing conservation]
\label{lem:moe}
Each token yields exactly $k$ (token, expert) pairs with weights summing
to one; the sorted offset array is monotone with $o_0=0$ and $o_E=Nk$
(Eq.~\eqref{eq:moe-offsets}), so every pair lands in exactly one expert
block without dropping or duplicating any pair, and the scatter-add reproduces
the baseline output (Eq.~\eqref{eq:moe}).
\end{lemma}
\noindent This single-GPU baseline is the correctness oracle that
every expert-parallel schedule (\ceprep--\cephyb) must match.
Routing conservation is precisely \textbf{Completeness}
and \textbf{Disjointness} for the token--expert work items because each is
processed exactly once; \textbf{data-race freedom} holds because the
combine is an atomic scatter-add. Being single-GPU, \cmoe\ raises no
\textbf{deadlock} obligation.

\paragraph{\ceprep\ Expert parallelism, replicated input ($\mathrm{dp}{=}1$, $\mathrm{tp}{=}\mathrm{ep}$).}
This is the boundary of the design space closest to the single-GPU
baseline. Every rank sees the same input, satisfying exactly
the replicated-input postcondition that \clinear's row-parallel
all-reduce delivers (Lemma~\ref{lem:row}). The experts are partitioned
disjointly across the $P$ ranks, so rank $r$ owns an expert set
$\mathcal{P}_r$ with $\bigsqcup_r \mathcal{P}_r = \{1,\dots,E\}$. Each
rank runs the (identical) router on the replicated input, computes only
its local experts' contributions: 
\begin{equation}
Y^{(r)}_i = \sum_{j:\, e_{ij}\in\mathcal{P}_r} w_{ij}\,
            \mathcal{E}_{e_{ij}}(X_i).
\label{eq:ep-partial}
\end{equation}
A single \texttt{all-reduce} then sums the partials into the full output,
replicated on every rank:
\begin{equation}
Y_i = \sum_{r=0}^{P-1} Y^{(r)}_i .
\label{eq:ep-allreduce}
\end{equation}
Because the expert partition is disjoint and covering, each
(token, expert) pair contributes to exactly one partial, so
Eq.~\eqref{eq:ep-allreduce} equals the baseline
Eq.~\eqref{eq:moe}. This schedule issues \emph{one} collective per
forward; the \texttt{all-reduce} is the only communication.

\begin{lemma}[Replicated-EP correctness]
\label{lem:ep-rep}
Under replicated input (the $\mathrm{dp}=1$ precondition, discharged by
Lemma~\ref{lem:row}) and a disjoint, complete expert partition, each
(token, expert) pair is computed by exactly one rank; one
\texttt{all-reduce} sums the partials into the baseline output
(Eq.~\eqref{eq:moe}) and replicates it on every rank using one collective.
\end{lemma}
\noindent The precondition is \clinear's replication guarantee
(Lemma~\ref{lem:row}) and the summed result is \cmoe's routing
conservation (Lemma~\ref{lem:moe}); \ceprep\ is where those two halves
first compose.
\emph{Goals.} The disjoint, complete expert partition gives
\textbf{Completeness} and \textbf{Disjointness}; the single
\texttt{all-reduce} is the synchronized combine (\textbf{data-race
freedom}) and, posted by every rank, is \textbf{deadlock-free}.

\paragraph{\ceppart\ Expert parallelism, partitioned input ($\mathrm{tp}{=}1$, $\mathrm{dp}{=}\mathrm{ep}$).}
At the opposite boundary, $\mathrm{tp}=1$ means the batch is
\emph{partitioned}: rank $r$ owns a disjoint token set $T_r$. A token on
rank $r$ routed to an expert on rank $r'\neq r$ has no local copy of that
expert, so dispatch is now structurally necessary because there is no
all-reduce shortcut. This needs a variable-length all-to-all
(\verb|all_to_all_single|): rank $r$ sends $s_{rr'}$ records to rank $r'$
and receives $s_{r'r}$ from it. Because the routing distribution, and
hence the per-pair counts, is data-dependent, a first fixed-size
all-to-all exchanges the counts before the payload is moved.

The process is as follows: (1)~Sort local tokens by destination
expert. (2)~A count-negotiating all-to-all, then a second all-to-all that
dispatches the tokens and their expert ids. (3)~Each rank re-sorts the
received tokens by local expert id, (4)~applies its group of experts, and
(5)~inverts that local sort. Steps (3) and (5) are the standard
$\texttt{sorted},\texttt{perm}=\mathrm{sort}(x);\ y[\texttt{perm}]=\mathrm{ffn}(\texttt{sorted})$
round-trip. (6)~A third all-to-all returns the outputs to their token
owners, and (7)~each rank scatter-adds them into its own output. The
correctness hinges on the collective preserving every record and on its
split sizes being count-symmetric,
\begin{equation}
s_{rr'} \;=\; \text{records $r$ sends to $r'$} \;=\; \text{records $r'$ receives from $r$},
\label{eq:a2a-symmetric}
\end{equation}
so no record is lost or duplicated in transit.

\begin{lemma}[Partitioned-EP correctness]
\label{lem:ep-part}
Under partitioned input ($\mathrm{tp}=1$) and a disjoint, complete expert
partition, the record-preserving, count-symmetric all-to-all
(Eq.~\eqref{eq:a2a-symmetric})
sends each (token, expert) pair to its expert's rank and returns each
result to its owner without losing or duplicating any record. Every rank thus
reconstructs its own tokens' baseline output (Eq.~\eqref{eq:moe}), keeping
the batch \emph{partitioned} rather than replicated.
\end{lemma}
\noindent \ceppart\ and \ceprep\ compute the \emph{same} baseline
(Eq.~\eqref{eq:moe}) but differ in precondition (partitioned vs.\
replicated input) and cost (three all-to-alls vs.\ one all-reduce). We exploit
their equivalence in Section~\ref{sec_integration}.
 \textbf{Completeness} and \textbf{Disjointness} hold
because the record-preserving, count-symmetric all-to-all sends and returns each work item
exactly once; the collectives provide the synchronized combine
(\textbf{data-race freedom}), and their fixed order gives
\textbf{deadlock freedom}.

\paragraph{\cephyb\ Expert parallelism, hybrid ($1<\mathrm{tp}<\text{world}$, general $\mathrm{tp}{\times}\mathrm{dp}=\mathrm{ep}$).}
The general interior combines both boundaries: attention runs
tensor-parallel within each TP group (\clinear--\cgqa), while the MoE
runs expert-parallel across the whole world (\ceppart). The MoE input is
therefore replicated \emph{within} a TP group (from the attention
row-parallel all-reduce, Lemma~\ref{lem:row}) but distinct \emph{across}
groups. Two adjustments to \ceppart\ follow. (1)~To avoid the
$\mathrm{tp}$-fold redundant compute that would result if every rank in a
group processed the same replicated tokens, each rank takes a disjoint
$1/\mathrm{tp}$ stripe of its group's tokens, fixed by its TP rank.
(2)~After the expert-parallel dispatch/compute/combine, an
\verb|all_gather| within the TP group re-assembles the full output,
restoring the replicated-within-group invariant that the next attention
block expects. The block thus interleaves two sub-group collectives: an
EP-scoped all-to-all and a TP-scoped all-gather.

\begin{lemma}[Hybrid striping and sub-group structure]
\label{lem:ep-hyb}
The within-group token striping is a deterministic disjoint partition
fixed by TP rank; the world-wide EP dispatch is count-symmetric as in
\ceppart, and the closing TP-group all-gather restores
replicated-within-group output. The two sub-group collectives are posted
in a fixed order on every rank, so none waits on a call another never
posts (deadlock-freedom).
\end{lemma}
\noindent The \emph{end-to-end}
equivalence of the hybrid block to the single-GPU baseline
(Eq.~\eqref{eq:moe}), which would compose the TP-group striping, the
expert-parallel dispatch, and the all-gather, is not needed for the
schedule replacement studied below; here we establish the per-component
structural invariants (deterministic
disjoint striping, deadlock-free sub-group scheduling) on which that
theorem rests.
The striping plus the expert partition give
\textbf{Completeness} and \textbf{Disjointness}; the two sub-group
collectives provide the synchronized combine (\textbf{data-race
freedom}), and their fixed cross-group order is where \textbf{deadlock
freedom} is most delicate. This is precisely the invariant
Lemma~\ref{lem:ep-hyb} isolates.

\paragraph{\cfused\ Fused MoE Triton kernel.}
Across \cmoe--\cephyb, the per-expert compute on a device applies
$E_\text{local}$ separate feed-forward networks, one per local expert, requiring
$O(E_\text{local})$ kernel launches. The standard optimization fuses them
into a single \emph{grouped matmul} 
kernel that launches once, tiling all experts' token blocks into one grid. Each program instance owns one
$(\text{row-tile},\ \text{column-tile})$ pair and multiplies its token
tile by the weight of the expert that owns those rows.

For example, with $3$ experts, $8$ tokens, offset array $[0,2,5,8]$, and a
row-tile size of $2$: expert~0 spans rows $[0,2)$ ($1$ tile), expert~1
rows $[2,5)$ ($\lceil 3/2\rceil = 2$ tiles), expert~2 rows $[5,8)$ ($2$
tiles), for $5$ row-tiles total. Two small dispatch tables, built once on
the host, drive the kernel: a tile-to-expert map $[0,1,1,2,2]$ and a
tile-to-within-expert-offset map $[0,0,1,0,1]$. Each program looks up its
expert, forms Triton block pointers into the token and weight tensors,
and accumulates the matmul over the $K$ dimension, which is the token hidden dimension; the tail of each
expert's last tile is masked by zero-padding, which is the identity for
matmul accumulation. The kernel launches as a
$\texttt{row\_tiles}\times\texttt{col\_tiles}$ 2-D grid.

\begin{lemma}[Grouped-matmul tile coverage]
\label{lem:fused}
The dispatch tables map every output tile to exactly one program and one
owning expert. The assignments are disjoint and covering, so each token block is
multiplied by exactly its expert's weight, and the per-tile
$K$-reduction computes the intended matmul (zero-padding leaves partial
tiles unaffected).
\end{lemma}
\noindent We verify Lemma~\ref{lem:fused} at the Triton \emph{DSL level}: the
dispatch-table lookup, per-program tile indexing, and $K$-axis reduction
are modelled as Verus spec functions, and we machine-check tile coverage,
tile disjointness, and $K$-reduction correctness. 
 Tile coverage and tile disjointness are exactly
\textbf{Completeness} and \textbf{Disjointness} for the kernel's output
tiles, and that same tile disjointness is on-device \textbf{data-race
freedom}. With no collective, \cfused\ raises no \textbf{deadlock}
obligation.

%% file: integration_wei.tex
All measurements use the full GSM8K test set (1{,}319 problems, 5-shot prompting with greedy decoding) on
Qwen3-30B-A3B over A100-80GB GPUs. \emph{Strict}/\emph{flex} are GSM8K exact-match
accuracy, and \emph{tok/s} is completion tokens ($337{,}664$ per run, identical across
configurations) divided by the generation wall-clock (model preloaded; prefill+decode
only, excluding the ${\sim}60$\,s one-time load and warmup). Accuracy remains between $0.89$ and $0.90$ across kernels and schedules.
The tables below therefore focus on throughput.

\begin{table}[t]
  \centering
  \caption{Single-GPU kernel comparison ($\mathrm{ep}{=}1$: all 128 experts on one GPU,
    no collective), with a Python per-expert loop compared against a fused Triton grouped GEMM.}
  \label{tab:single-gpu-kernel}
  \begin{tabular}{lrrr}
    \toprule
    Kernel & Time (s) & tok/s & Strict \\
    \midrule
    Loop  & 2205 & 153 & 0.8939 \\
    Fused &  439 & 769 & 0.8886 \\
    \bottomrule
  \end{tabular}
\end{table}

\Cref{tab:single-gpu-kernel} isolates the expert kernel on a single device, where the
whole MoE runs locally and no collective is on the path. Fusing the 128 per-expert GEMMs
into one grouped GEMM cuts the generation wall-clock from $2{,}205$\,s to $439$\,s,
a $5.0\times$ speedup ($153\!\to\!769$ tok/s), at unchanged accuracy. This is the
kernel's effect in isolation; the schedules in the rest of the section wrap tensor-,
data-, and expert-parallelism around this same box.

\begin{table}[t]
  \centering
  \caption{Loop vs.\ fused kernel across the four $\mathrm{TP}\times\mathrm{DP}$ layouts
    on 8 GPUs ($\mathrm{ep}=\mathrm{TP}\times\mathrm{DP}=8$, hybrid dispatch).}
  \label{tab:dp-tp-sweep}
  \begin{tabular}{ccrrrrrr}
    \toprule
    & & \multicolumn{3}{c}{Fused} & \multicolumn{3}{c}{Loop} \\
    \cmidrule(lr){3-5}\cmidrule(lr){6-8}
    TP & DP & Strict & Time (s) & tok/s & Strict & Time (s) & tok/s \\
    \midrule
    8 & 1 & 0.8954 & 238.8 & 1414 & 0.9022 & 296.4 & 1139 \\
    4 & 2 & 0.9045 & 165.6 & 2040 & 0.9045 & 205.9 & 1640 \\
    2 & 4 & 0.8969 &  95.3 & 3543 & 0.8923 & 113.5 & 2976 \\
    1 & 8 & 0.8999 &  89.8 & 3762 & 0.8992 & 107.9 & 3131 \\
    \bottomrule
  \end{tabular}
\end{table}

\Cref{tab:dp-tp-sweep} sweeps the four $(\mathrm{TP},\mathrm{DP})$ layouts admitted by
$\mathrm{TP}\times\mathrm{DP}=\mathrm{ep}=8$, with each kernel. The fused kernel is faster
at every layout (e.g.\ $1414$ vs.\ $1139$ tok/s at $\mathrm{TP}{=}8$), but the larger lever
is the split itself: shifting work from tensor to data parallelism takes the fused engine
from $238.8$\,s at $(8,1)$ to $89.8$\,s at $(1,8)$, a $2.66\times$ gain, because a smaller
TP degree removes a per-layer all-reduce from the critical path. Kernel and schedule
compose, so the fastest configuration pairs the fused kernel with $\mathrm{DP}{=}8$.

\begin{table}[t]
\centering
\caption{Expert-parallel schedules at a fixed fused kernel; speedup is relative to the
C8 hybrid-dispatch reference at $\mathrm{DP}{=}1$.}
\label{tab:ep-schedules}
\begin{tabular}{@{}llcccccc@{}}
\toprule
Config & MoE schedule & TP & DP & GSM8K & Gen.\ time (s) & tok/s & Speedup \\
\midrule
C8 (ref) & hybrid dispatch      & 8 & 1 & 0.8954 & 238.8 & 1414 & 1.00$\times$ \\
C6       & \texttt{all\_reduce} & 8 & 1 & 0.8976 & 207.8 & 1625 & 1.15$\times$ \\
C8       & hybrid dispatch      & 4 & 2 & 0.9045 & 165.6 & 2040 & 1.44$\times$ \\
C8       & hybrid dispatch      & 2 & 4 & 0.8969 &  95.3 & 3543 & 2.51$\times$ \\
C7       & hybrid dispatch      & 1 & 8 & 0.8999 &  89.8 & 3762 & 2.66$\times$ \\
\bottomrule
\end{tabular}
\end{table}

\Cref{tab:ep-schedules} holds the fused kernel fixed and varies the expert-parallel
schedule. At $\mathrm{DP}{=}1$ the input is replicated across ranks, so the lean
\texttt{all\_reduce} schedule (C6) can replace hybrid dispatch's four all-to-alls and a
gather with a single all-reduce per layer, running $1.15\times$ faster. The remaining
rows are the hybrid schedule's pure data-parallel scaling, reaching $2.66\times$ at
$\mathrm{DP}{=}8$. This is the same TP-shrinking effect as in \Cref{tab:dp-tp-sweep}, read here
as a schedule choice. Since every row holds the oracle accuracy, the schedule is a free
throughput knob, not an accuracy trade-off.

\begin{table}[t]
  \centering
  \caption{nano-vLLM (fused kernel) vs.\ production vLLM (native DP+EP serve), by layout.
    $^{\dagger}$nano uses its best EP mode per layout (\texttt{all\_reduce} at
    $\mathrm{DP}{=}1$, hybrid for $\mathrm{DP}{>}1$).}
  \label{tab:nano-vs-vllm}
  \begin{tabular}{ccrrrrrrr}
    \toprule
    & & \multicolumn{3}{c}{nano-vLLM (fused)} & \multicolumn{3}{c}{vLLM (DP+EP)} & \\
    \cmidrule(lr){3-5}\cmidrule(lr){6-8}
    TP & DP & Strict & Time (s) & tok/s & Strict & Time (s) & tok/s & vLLM$\times$ \\
    \midrule
    8 & 1$^{\dagger}$ & 0.8976 & 207.8 & 1625 & 0.8992 & 141.6 & 2385 & 1.47 \\
    4 & 2 & 0.9045 & 165.6 & 2040 & 0.8961 &  90.8 & 3718 & 1.82 \\
    2 & 4 & 0.8969 &  95.3 & 3543 & 0.8961 &  65.3 & 5173 & 1.46 \\
    1 & 8 & 0.8999 &  89.8 & 3762 & 0.8954 &  34.5 & 9797 & 2.60 \\
    \bottomrule
  \end{tabular}
\end{table}

\Cref{tab:nano-vs-vllm} places the from-scratch engine beside production vLLM at matched
accuracy, each engine in its best configuration per layout. vLLM is faster everywhere:
$1.47\times$ at $(\mathrm{TP}{=}8,\mathrm{DP}{=}1)$ widening to $2.60\times$ at
$(\mathrm{TP}{=}1,\mathrm{DP}{=}8)$, showing the advantage provided by its hand-tuned fused kernels and
continuous-batching scheduler buy over a compact, verified reimplementation. Both engines
benefit from data parallelism in the same direction, so the verified build tracks
production behavior while trailing it by a modest, bounded constant. The vLLM figures are the end-to-end throughput of its online DP+EP server driven
at full request concurrency. This reflects the realistic client-side experience because $\mathrm{DP}{>}1$
runs only in the online server.